\documentclass[letterpaper,journal]{IEEEtran}
\usepackage{amsmath,amsfonts}
\usepackage{algorithmic}
\usepackage{algorithm}
\usepackage{array}
\usepackage[caption=false,font=normalsize,labelfont=sf,textfont=sf]{subfig}
\usepackage{textcomp}
\usepackage{stfloats}
\usepackage{url}
\usepackage{verbatim}
\usepackage{graphicx}
\usepackage{booktabs}
\usepackage{cite}
\begin{document}

\bstctlcite{IEEEauthorControl}

\title{RASP: Recovery-Aware Scheduling and Planning for Mobile Manipulation under Task Insertion}

\author{Hao Yang$^{1}$,
        Zhixuan Zhao$^{2}$,
        Weiming Tang$^{2}$,
        Xiaoshi Li$^{3}$,
        and Yunxiao Shan$^{2,4,\dagger}$%
\thanks{$^{1}$Hao Yang is with the School of Aeronautics and Astronautics,
Sun Yat-sen University, Shenzhen, China
(e-mail: yangh627@mail2.sysu.edu.cn).}%
\thanks{$^{2}$Zhixuan Zhao, Weiming Tang, and Yunxiao Shan are with the School of
Artificial Intelligence, Sun Yat-sen University, Zhuhai, Guangdong 510275,
China (e-mail: zhaozhx8@mail2.sysu.edu.cn; tangwm7@mail2.sysu.edu.cn;
shanyx@mail.sysu.edu.cn).}%
\thanks{$^{3}$Xiaoshi Li is with NEOSEA ROBOTICS.INC, Zhuhai, China, and also with
the School of Microelectronics Science and Technology, Sun Yat-sen University,
Zhuhai, Guangdong 510275, China
(e-mail: lixsh63@mail2.sysu.edu.cn).}%
\thanks{$^{4}$Yunxiao Shan is also with the Southern Marine Science and Engineering
Guangdong Laboratory, Zhuhai, Guangdong 519000, China.}%

\thanks{\textit{$^{\dagger}$Corresponding author: Yunxiao Shan.}}
}



\IEEEpubid{0000--0000~\copyright~2026 IEEE}

\maketitle

\begin{abstract}
Task insertion in household mobile manipulation requires
robots to serve new requests while preserving unfinished
tasks. Delayed switching prolongs user waiting, whereas
premature switching may increase execution costs and
compromise task completion.
We propose Recovery-Aware Scheduling and Planning,
a closed-loop framework that integrates partial-order task
planning with spatial, temporal, and gripper-state reasoning.
RASP evaluates switching and recovery costs to guide
large language model subgoal selection.
We construct an evaluation set of 233 task-insertion
episodes in AI2-THOR.
RASP achieves the highest joint success rate among
five methods, reaching 92.27\% with Qwen3.7-Plus and
94.85\% with DeepSeek-V4.1-Flash.
At matched joint success rates, RASP reduces response
time relative to sequential execution and remaining
makespan relative to immediate switching.
We further demonstrate its feasibility on a wheeled
dual-arm robot in a three-room household testbed.
\end{abstract}


\section{Introduction}
\label{sec:introduction}

Hierarchical embodied agent systems separate high-level task
planning from navigation and
manipulation~\cite{hlsm,min2021film,hedegaard2026tasp}.
Large language models (LLMs) and vision language models (VLMs)
increasingly serve as high-level
planners~\cite{saycan,hirobot,huang2025points2plan}.
They translate instructions into subgoals.
Existing approaches revise sub-goals using execution
feedback~\cite{song2023llmplanner,InnerMonologue},
synthesize executable
programs~\cite{progprompt,code},
or refine task models through symbolic
planning~\cite{wang2026srmp}.

\begin{figure}[t]
    \centering
    \includegraphics[width=\columnwidth]{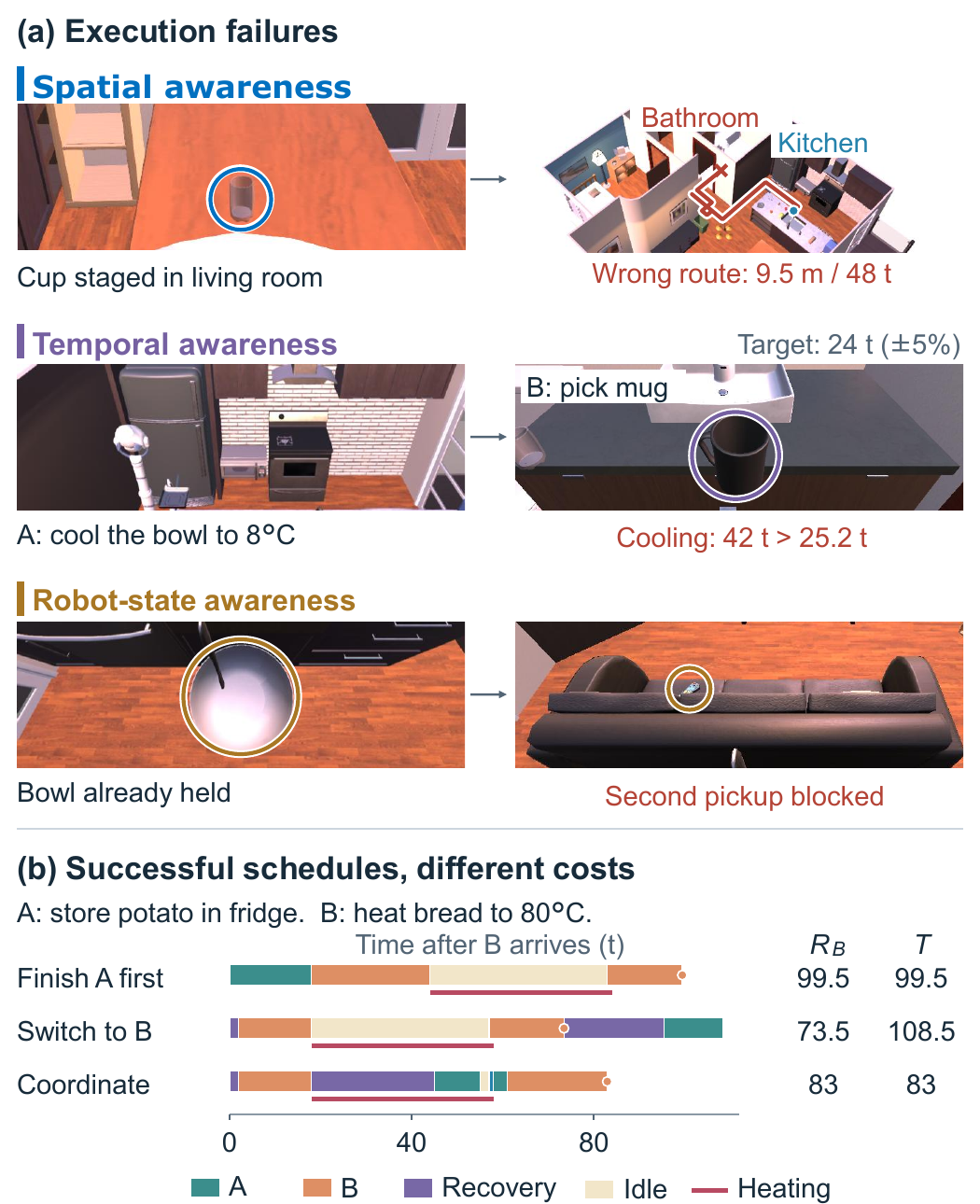}
    \caption{Task insertion in household mobile manipulation.
    (a) Three independent baseline failures replayed
    in AI2-THOR.
    (b) Three successful scripted schedules for a
    separate task pair.
    Response time $R_B$ and remaining makespan $T$
    measure the time from the arrival of $B$ to
    completion of $B$ and both tasks, respectively.}
    \label{fig:task-insertion}
\end{figure}

Building on this hierarchy, household robots update
spatial representations during
manipulation~\cite{yan2025dynamic}
and adapt plans to visual feedback or human
guidance~\cite{replanvlm,cho2026binder,inteliplan}.
Some planners also anticipate future
requests~\cite{anticipate,grannen2025provox}.
In practice, a new request $B$ may arrive before
the robot completes initial task $A$.
We study \emph{task insertion} with both tasks still
active and no fixed execution order.
The user determines when $B$ arrives, and the robot decides when to switch. Under a first-in, first-out (FIFO) policy, the robot
completes task $A$ before starting task $B$.
For long-horizon tasks, this policy can lead to excessive
waiting times and reduce user satisfaction.
Immediate task switching can reduce waiting times but
may incur additional costs. 

Prior work addresses task suspension and
resumption~\cite{gierse2016interruptible}.
Robot task scheduling further considers travel
time and temporal constraints to improve service
efficiency~\cite{booth2016mixed,botros2023waiting}.
Kim et al. schedule compatible work during waiting
intervals in an existing plan~\cite{kim2026timingawareplanning}.
CIRRA integrates incoming instructions into ongoing
plans at shared locations~\cite{zhang2026cirra}.
PIFR studies navigation resumption under a prescribed
execution order~\cite{liu2026preemptive}. In our setting, however, both tasks remain active without a fixed execution order. 
\IEEEpubidadjcol
In household mobile manipulation, the robot's physical
state at the time of switching affects both the feasibility
and cost of subsequent task resumption. This raises a fundamental question: 
\emph{When should the robot switch tasks, and what
transition actions should it perform to ensure reliable
and efficient execution of both tasks?}

Task insertion increases planning complexity. Fig.~\ref{fig:task-insertion}(a) illustrates three representative baseline failures. In the first case, the robot moves a cup to the living room but returns to the bathroom to retrieve it. In the second, it exceeds the cooling time limit for a bowl while fetching a mug. In the third, it attempts to grasp a remote control with an 
occupied gripper. These failures highlight the need for spatial, temporal, and robot-state awareness. In Fig.~\ref{fig:task-insertion}(b), a request to heat
bread arrives while the robot holds a potato for storage.
Finishing storage first delays the new request.
Setting the potato down and completing the heating
task first yields the shortest response time.
Retrieving and storing the potato during heating
yields the shortest remaining makespan.
We prioritize joint task completion.
Among feasible schedules, we seek to reduce response
time while limiting the remaining makespan. 

To address the challenges of execution feasibility and scheduling efficiency, we propose \emph{Recovery-Aware Scheduling and Planning} (RASP).
An LLM creates a partial-order dependency graph from both instructions.
RASP uses observations and execution history to track
object locations, elapsed processing time, and gripper
occupancy.
A bounded search estimates travel and retrieval costs,
checks manipulation preconditions, and predicts
deadline violations.
The scheduler favors earlier completion of $B$ under
a soft limit on predicted remaining makespan. The LLM selects one subgoal at a time using the schedule, current observations, and execution feedback. To evaluate execution reliability and scheduling
efficiency under task insertion, we construct a test set of 233 episodes in a multi-room AI2-THOR environment~\cite{ai2thor,procthor}.
RASP achieves the highest joint success rate among
the five methods, reaching 92.27\% with Qwen3.7-Plus
and 94.85\% with DeepSeek-V4.1-Flash.
It outperforms FIFO, the strongest baseline.
At matched levels of joint success, RASP reduces
the response time threshold relative to FIFO and
the remaining makespan threshold relative to
immediate switching.
These results demonstrate the effectiveness of RASP
in improving execution reliability while balancing
request responsiveness and overall execution efficiency. We deploy and test RASP on a wheeled dual-arm mobile
manipulator in a three-room household testbed(see Section ~\ref{deployment} for details).

Our contributions are threefold.
\begin{itemize}
    \item We formulate task insertion in household mobile
    manipulation and introduce an evaluation protocol
    that jointly assesses execution reliability and
    scheduling efficiency.

    \item We propose RASP, a recovery-aware framework
    that decouples task dependencies from execution
    order and anticipates the consequences of task
    switching through spatial, temporal, and
    gripper-state reasoning.

    \item We establish the effectiveness of RASP across
    two LLM families, analyze the contribution of each
    reasoning component, and demonstrate real-world
    deployment on a dual-arm mobile manipulator.
\end{itemize}

\section{Related Work}
\label{sec:related-work}

\subsection{LLM-Based Robot Task Planning}

LLM-based planners ground language instructions in robot
capabilities and scene geometry.
SayCan ranks candidate actions using language scores and
learned affordances~\cite{saycan}.
SayPlan combines hierarchical 3D scene graphs with
classical path planning~\cite{sayplan}.
ProgPrompt and Code as Policies generate executable
programs over robot APIs~\cite{progprompt,code}.
ProgPrompt also inserts assertions and recovery actions
into generated plans.
Recent methods use planner feedback and symbolic
verification to detect errors in task models and
programs~\cite{wang2026srmp,neuro-symbolic}. During execution, planners use scene observations and
human guidance to revise subgoals~\cite{song2023llmplanner,inteliplan}.
ReplanVLM and CoPAL correct planning and execution
errors~\cite{replanvlm,copal}. BINDER continuously monitors the scene to detect changes
during mobile manipulation~\cite{cho2026binder}.
Inner Monologue further demonstrates user-directed task
switching and resumption~\cite{InnerMonologue}.
ReSteer improves the ability of manipulation policies
to follow revised instructions during
execution~\cite{chen2026resteerquantifyingrefiningsteerability}. Task insertion requires the planner to preserve both goals.
A subgoal can satisfy its immediate preconditions yet
leave too little time to resume an earlier task.

\subsection{Task Insertion, Resumption, and Scheduling}

Robot scheduling links service order to travel costs
and delays. Booth et al. minimize the sum of completion times under time windows and travel constraints~\cite{booth2016mixed}.
Botros et al. optimize accumulated waiting times for
dynamically arriving requests~\cite{botros2023waiting}.
Anticipate \& Act incorporates predicted household
tasks into a classical planner~\cite{anticipate}.
ProVox infers user intent to personalize proactive
assistance~\cite{grannen2025provox}.
Given an existing plan, Kim et al. schedule compatible
work during autonomous processes such as
heating~\cite{kim2026timingawareplanning}. In mobile manipulation, a switch may require physical
preparation. IntrGolog models intermediate actions for
suspension and resumption, including setting down
a held object~\cite{gierse2016interruptible}. $\mathcal{P}^{3}$ uses priorities and dependencies to
schedule competing tasks and resume pending
work~\cite{zhou2025mathcal}.
CIRRA integrates nonemergency requests at shared
locations while preserving the relative order of
existing subtasks~\cite{zhang2026cirra}.
PIFR studies navigation resumption under a prescribed
order of service~\cite{liu2026preemptive}. Our formulation separates request arrival from task
switching. Both goals remain active, and neither task has fixed precedence.

\subsection{Household Benchmarks and Task-Insertion Evaluation}

ALFRED and ALFWorld evaluate household instruction
following in embodied and text-based
environments~\cite{shridhar2020alfred,shridhar2020alfworld}.
BEHAVIOR and BEHAVIOR-1K specify household activities
through predicates over world
states~\cite{srivastava2022behavior,li2023behavior}.
TEACh and PARTNR extend evaluation to dialogue and
collaborative planning~\cite{padmakumar2022teach,chang2025partnr}.
ORS3D-60K evaluates spatial grounding and parallel
scheduling for composite instructions~\cite{liang2026cook}. Other benchmarks introduce new instructions during
execution. DTU-Bench tests adaptation to revised goals at different execution stages~\cite{jiang2026dynamic}.
CHIRP measures agreement with reference decisions and
checks the resulting plans in a symbolic
simulator~\cite{zhang2026cirra}.
PIFR separately measures inserted-task completion and
navigation resumption~\cite{liu2026preemptive}.
Joint task feasibility depends on both the task pair
and the robot's state at request arrival.
We construct 233 task-insertion episodes in a multi-room
AI2-THOR environment~\cite{ai2thor,procthor}. We evaluate joint task success, response time, and remaining makespan while allowing alternative schedules.

\section{Problem Definition and Dataset Construction}
\label{sec:problem_data}

\subsection{Problem Definition}

We consider a household mobile manipulator that can hold at
most one object at a time. For each task
$\tau_i=(\ell_i,G_i,\Phi_i)$, the planner receives the instruction
$\ell_i$. We reserve the terminal goals $G_i$ and execution
constraints $\Phi_i$ for evaluation.
Request $B$ arrives at time $r$ during task $A$.
Both tasks remain valid in the same scene. The planner decides
when to switch, which transition actions to execute, and how
to order the remaining subgoals. We prioritize joint completion. Among feasible schedules, we seek to reduce the response
time of $B$ while limiting the remaining makespan.

\textbf{Execution model.}
The controller decomposes each subgoal into execution steps
(Table~\ref{tab:execution-steps}). We define a step as the
smallest unit of execution at the scheduling interface.
Each translation or turn constitutes one step.
We treat each manipulation attempt as a non-preemptible
primitive. 


\begin{table}[th]
    \centering
    \caption{Execution steps and waiting intervals in the simulation}
    \label{tab:execution-steps}
    \footnotesize
    \setlength{\tabcolsep}{2pt}
    \renewcommand{\arraystretch}{1.09}
    \begin{tabular*}{\columnwidth}{@{\extracolsep{\fill}}llr@{}}
    \hline
    \textbf{Class} & \textbf{Operation} & \textbf{Duration}\\
    \hline
    Base motion & Move $0.25$\,m forward, backward, left, or right & $1t$\\
                & Turn $90^\circ$ left or right & $1t$\\
    View and posture & Tilt the camera up or down & $0.5t$\\
                     & Crouch or stand & $1t$\\
    \hline
    Manipulation & Pick up or place an object & $2t$\\
                 & Open or close a door, drawer, or lid & $3t$\\
                 & Switch a device on or off & $1t$\\
    \hline
    Attended work & Perform one washing step & $1t$\\
                  & Advance slicing or execute the final cut & $1t$\\
    \hline
    Explicit wait & Advance the clock by $d$ & $d$\\
    \hline
    \end{tabular*}
\end{table}

\textbf{Logical time.}
The simulation uses a shared logical clock with base unit $t$.
We assign nominal durations based on practical experience
and use the same values for all methods.
Each dispatched step $a_j$ advances the clock by its duration
$\delta(a_j)$, even if it fails. Explicit waits advance the clock
without adding execution steps. Planning, state queries, and commands
rejected before dispatch consume no simulated time.

\textbf{Insertion and resumption.}
We insert $B$ after a selected execution step $a_k$ of $A$.
With the clock initialized to zero, the arrival time is
$r=\sum_{j=1}^{k}\delta(a_j)+W_k$, where $W_k$ is the
cumulative waiting time before insertion.
The planner may switch immediately or continue $A$.

\subsection{Dataset Construction}
We conduct experiments in a fixed configuration of
\texttt{ArchitecTHOR-Val-00} in
AI2-THOR~\cite{ai2thor,procthor}.
The environment comprises a kitchen, a living room, a bedroom, a bathroom, and a hallway.
It provides 309 navigable positions, 47 manipulable objects, 23 support surfaces, and 14 containers.
We define nine task types (Table~\ref{tab:seed_types})
and specify terminal goals and execution constraints
for each type.
We enumerate eligible objects using privileged
simulator metadata.
Through few-shot prompting, we provide Qwen4-Max
with object properties, spatial relations, and
manually annotated instruction--subgoal pairs.
The model filters out implausible tasks and generates
instructions with corresponding subgoal sequences.
Instructions explicitly specify relevant locations
and processing targets to minimize ambiguity. We replay each generated sequence in AI2-THOR
and record the execution steps.
We verify both the final state and execution history
against the predefined success criteria.
This procedure yields 129 validated seed tasks
across nine task types.

\begin{figure}[th]
    \centering
    \includegraphics[width=\columnwidth]{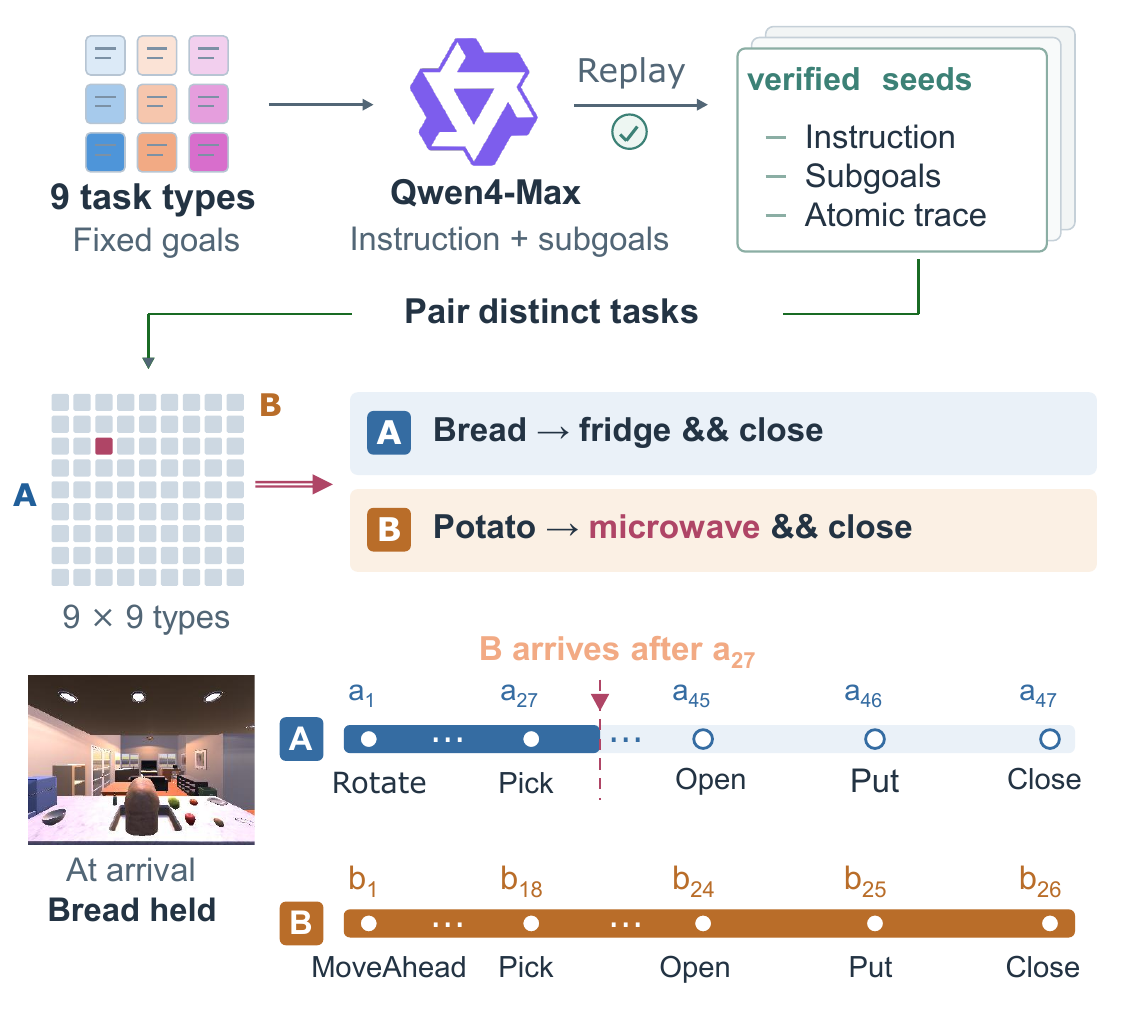}
    \caption{Episode construction from 85 distinct seeds used in pairing.
    The reference traces for $A$ and $B$ contain 47 and 26
    steps, respectively. Only the first 27 steps of $A$ are
    fixed in this example.}
    \label{fig:data-construction}
\end{figure}

\begin{table}[t]
    \centering
    \caption{Distinct seed tasks in the full library.}
    \label{tab:seed_types}
    \footnotesize
    \setlength{\tabcolsep}{1.5pt}
    \begin{tabular*}{\columnwidth}{@{\extracolsep{\fill}}llrrr@{}}
        \hline
        \textbf{Task type} & \textbf{Required operation}
        & \textbf{All} & \textbf{Paired} & \textbf{Test} \\[1pt]
        \hline
        Surface placement & Place item on surface & 20 & 13 & 9 \\
        Container transport & Load and carry to surface & 20 & 11 & 10 \\
        Enclosed placement & Store item and close door & 12 & 9 & 9 \\
        Enclosed transport & Store loaded container and close & 9 & 9 & 9 \\
        Navigation and operation & Approach and change state & 20 & 12 & 9 \\
        Heating & Heat to target and return item & 20 & 12 & 11 \\
        Cooling & Cool to target and return item & 20 & 11 & 9 \\
        Washing & Wash and return item & 3 & 3 & 3 \\
        Slicing & Slice item and return tool & 5 & 5 & 2 \\
        \hline
        \textbf{Total} & & \textbf{129} & \textbf{85} & \textbf{71} \\
        \hline
    \end{tabular*}
\end{table}
For each of the $9\times9$ ordered type combinations, we
shuffle pairs of distinct seeds and retain the first pair
to pass sequential replay in a shared scene. The resulting
81 pairs use 85 distinct seeds. Each episode $(A,B,k)$ introduces $B$ after step $k$ of $A$.
In Fig.~\ref{fig:data-construction}, the robot must store bread
in the refrigerator. Just after grasping the bread ($k=27$),
it receives a request to place a potato in the microwave.
From this shared state, each planner decides where to put
the bread before grasping the potato.
We sample arrivals in the first third and last quarter of
navigation, after pickup, before heating or cooling, and
during washing or slicing. Excluding prompt and development
tasks and their semantic equivalents leaves 575 of 698
episodes across 66 pairs. We sample up to four arrivals per
pair without replacement, yielding 262 candidates.
We verify each arrival state and replay the remainder of $A$
followed by $B$ without resetting the scene. 
Joint verification retains 233 episodes from 65 pairs
and 71 distinct seeds.




\section{Methodology}
\label{sec:methodology}
\begin{figure*}[t]
    \centering
    \includegraphics[width=\textwidth]{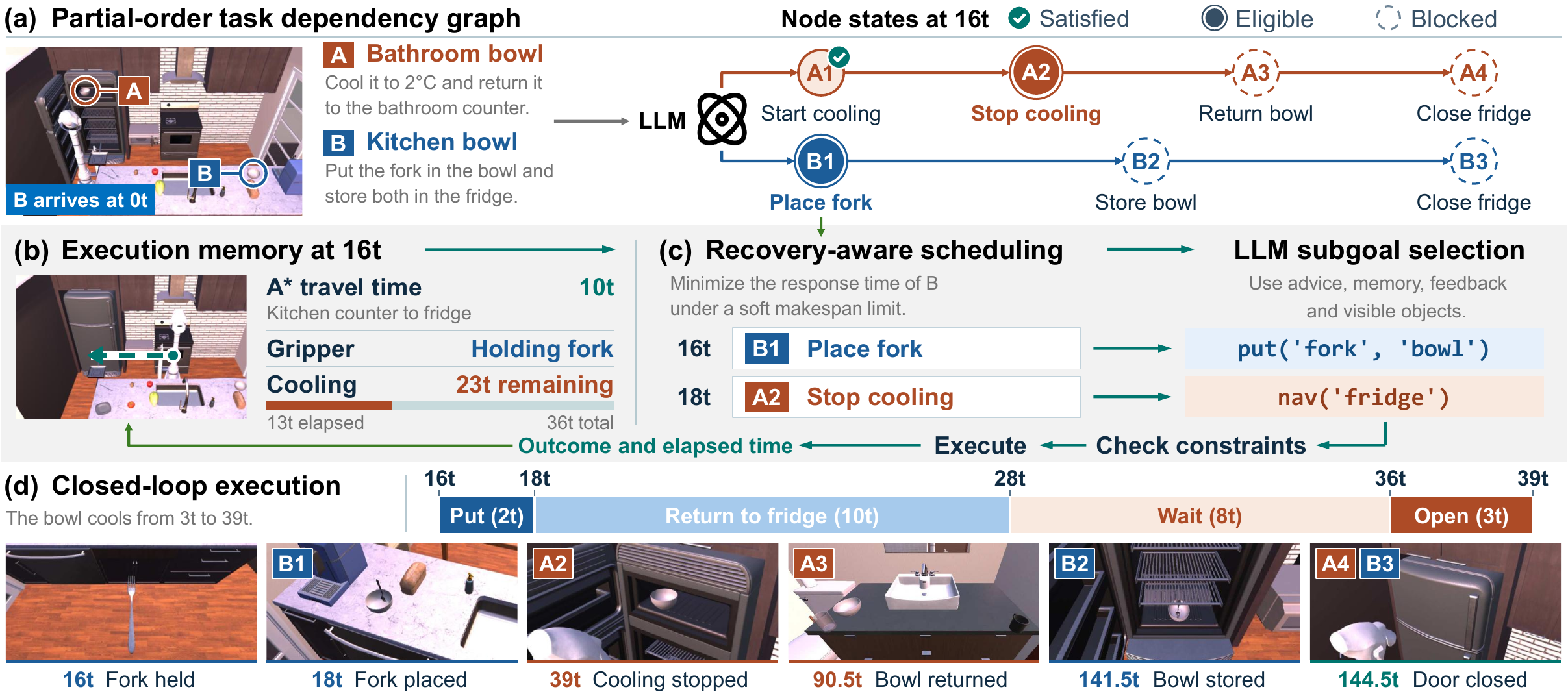}
    \caption{Overview of RASP.
(a) The partial-order task dependency graph allows the
robot to place the fork in the kitchen bowl ($B$) while
the bathroom bowl cools ($A$).
(b) At $16t$, the robot holds the fork with $23t$ of
cooling remaining.
(c) The LLM selects the next subgoal using scheduling
advice, execution memory, and feedback.
(d) The robot places the fork at $18t$ and returns to
the refrigerator to stop cooling at $39t$.
Snapshots show a verified AI2-THOR replay.
All timestamps are relative to the arrival of task~$B$.}
    \label{fig:rasp-framework}
\end{figure*}

To ensure reliable task completion and balance the response time of $B$ against the remaining makespan, we propose RASP, as illustrated in Fig.~\ref{fig:rasp-framework}. RASP first constructs a partial-order task dependent graph from both instructions to decouple task dependencies from execution order. It then maintains an execution memory and evaluates
candidate schedules through spatial, temporal, and
gripper-state reasoning.
The resulting scheduling advice guides the LLM in selecting
the next subgoal.
Execution feedback continuously updates the memory and
supports subsequent planning.

\subsection{Partial-Order Task Dependency Graph}
\label{sec:rasp-graph}
Task insertion requires the robot to preserve unfinished task goals and coordinate the execution of two task. A fixed subgoal sequence restricts scheduling flexibility, while stepwise planning requires repeated inference of unfinished operations and their dependencies. This can lead to omitted operations and incorrect execution orders during task resumption. To address these challenges, RASP constructs a shared
partial-order task dependency graph to decouple task
requirements from execution order.
The graph preserves necessary precedence constraints
and allows independent operations to interleave.

At insertion, an LLM receives both instructions $\ell_A$
and $\ell_B$, the scene vocabulary, visible object names,
and the subgoal history of $A$. It constructs a directed
acyclic graph.
Each node represents an operation in predicate--argument form,
\begin{equation}
    v_i = \langle \tau_i, p_i, \mathbf{o}_i \rangle,
    \label{eq:rasp-node}
\end{equation}
where $\tau_i\in\{A,B\}$ identifies the task, $p_i$ denotes
the operation predicate, and $\mathbf{o}_i$ lists its arguments.
Each edge specifies a precedence constraint within or across
tasks. RASP validates predicate arguments and dependency
references and rejects cyclic graphs. A node specifies the required effect. The current state
determines how to achieve it. For example,
$\mathrm{Put}(\mathrm{fork},\mathrm{bowl})$ may require
navigation, visual search, pickup, and placement.
The robot can skip pickup if it already holds the fork. A pending operation becomes eligible for scheduling once
execution memory confirms all its prerequisites.
In Fig.~\ref{fig:rasp-framework}(a), A2 and B1 are eligible at $16t$.
Completing B1 at $18t$ makes B2 eligible.
The scheduler then chooses between stopping
the cooling process (A2) and transporting
the loaded bowl (B2).
This partial-order representation preserves task
dependencies while allowing flexible scheduling.

\subsection{State-Aware Scheduling and Recovery}
\label{sec:rasp-schedule}

The task dependency graph identifies eligible operations. Their feasibility and execution costs depend on the current robot and environment states.
RASP maintains an execution memory to track these states and evaluate alternative schedules. The memory records object locations, gripper occupancy, device states, and processing progress.
RASP initializes the memory from task instructions and
execution history.
It updates the memory after each execution attempt and
reevaluates the satisfaction of graph nodes. For each eligible operation, RASP generates candidate
subgoal sequences using predefined expansion rules.
It predicts state transitions for each candidate and
evaluates the subsequent recovery costs. Three mechanisms support this process
(Fig.~\ref{fig:rasp-framework}(b)).

\textbf{Spatial reasoning.}
RASP estimates navigation costs between task-relevant
locations using A$^*$ search.
It computes travel time from translation and rotation
costs along the planned path.
Each predicted motion updates the robot pose.
The scheduler accounts for both the cost of reaching
a temporary placement site and the cost of subsequent
object retrieval.
In real-world deployment, semantic SLAM provides the
map geometry and landmark locations required for
A$^*$ path planning and navigation cost estimation.

\textbf{Gripper-state reasoning.}
RASP tracks gripper occupancy through pickup and
placement feedback.
It checks the grasp requirements of subsequent operations
and retains the current grasp whenever feasible.
If an operation requires a free gripper, RASP evaluates
candidate placement sites.
It records the temporary object location and schedules
subsequent retrieval.
On the physical robot, we additionally employ a
multimodal model to verify gripper occupancy from
visual observations

\textbf{Temporal reasoning.}
Heating and cooling continue while the robot performs
other tasks.
RASP tracks the elapsed processing time and estimates
the time required to execute the next subgoal, return
to the appliance, and stop the process.
If the next subgoal risks exceeding the processing-time
limit, RASP prioritizes the return.
Upon arrival, it adjusts the remaining waiting time
based on the actual execution duration. Washing and slicing require continuous robot involvement.
RASP records the completed work before task switching
and resumes the remaining work upon return.

\subsection{Closed-Loop Subgoal Planning}
\label{sec:rasp-control}

Execution failures and inaccurate cost estimates can
invalidate a planned schedule.
RASP integrates scheduling advice with execution feedback to support closed-loop subgoal planning.
At each decision step, the scheduler recommends the next subgoal based on the selected execution order.
It also provides a short preview of subsequent subgoals and the predicted scheduling costs.
The LLM receives this advice alongside the task
instructions, dependency graph, execution memory,
visible object names, and recent execution feedback. It selects one subgoal at each decision step
(Fig.~\ref{fig:rasp-framework}(c)).

RASP checks each proposed subgoal against manipulation
preconditions and temporal constraints.
It also checks for repeated execution failures.
Invalid proposals trigger corrective feedback.
Executed actions consume time regardless of their
outcomes. After each execution attempt, RASP updates the memory
and checks the validity of the remaining scheduling advice.
It reuses valid advice to avoid unnecessary replanning.
Operation completion, execution failures, and scheduling
conflicts trigger replanning.
Two consecutive failures or rejected proposals trigger
a repair prompt with the corresponding failure reasons. The LLM determines when to terminate execution.
RASP checks the completion decision against its
internal memory.
The LLM determines when to terminate execution.
RASP checks the completion decision using its execution
memory and task dependency graph.
\section{Experiments}
\label{sec:experiments}
We first compare RASP with four baselines in terms of
joint task success, response time, and remaining makespan. We then conduct ablation studies to assess the contribution of each component to execution reliability and scheduling efficiency.

\subsection{Experimental Setup}
\textbf{Evaluation data.}
We use one multi-room AI2-THOR home,
\texttt{ArchitecTHOR-Val-00}~\cite{ai2thor,procthor}.
The test set contains 233 replay validated episodes from
65 ordered pairs across nine task types.
Each planner replays the same prefix of $A$ before receiving $B$.
Both tasks remain active in the same scene. The robot can
hold one object at a time. Planners receive the instructions,
scene vocabulary, visible object names, and subgoals history.

\textbf{Models and budgets.}
We evaluate each planner with Qwen3.7-Plus and DeepSeek-V4.1-Flash. The budget for both models is 8,192 output tokens per call. After $B$ arrives, we allow up to 30 subgoals per task. We score one final outcome per episode.

\textbf{Evaluation metrics.}
An episode succeeds if both tasks satisfy their terminal
goals and execution constraints. Let $\mathcal{S}$ denote
the set of successful episodes. We compute the joint success
rate as $\mathrm{JSR}=|\mathcal{S}|/N$ over all $N=233$ episodes.

Let $r$ denote the arrival time of $B$ and $C_i$ the earliest
time from which task $i$ remains complete until the episode ends.
We define the response time of $B$ and the remaining makespan as
\begin{equation}
    R_B=C_B-r,\qquad T=\max\{C_A,C_B\}-r.
    \label{eq:exp-times}
\end{equation}
Both measures include failed action attempts and explicit
waits but exclude planning and model inference. Averaging times over successful episodes can favor methods
that solve only easier tasks. We therefore fix the target
fraction $p$ of all episodes that must achieve joint success.
The response threshold $d_R(p)$ is the smallest time limit
for completing $B$ in at least $\lceil pN\rceil$ jointly
successful episodes.
The makespan threshold $d_T(p)$ applies the same criterion
to the completion of both tasks.
We compute the thresholds independently and report
NR (not reached) if $\mathrm{JSR}<p$.
Table~\ref{tab:rasp-main} reports both thresholds at
25\%, 50\%, and 75\% coverage.

\subsection{Baselines}
\label{sec:exp-baselines}

\textbf{Fixed execution orders.}
We first compare the cost of deferring $B$ with the cost of
suspending $A$. Both policies use an LLM to estimate the
current room and held object before planning each task. \emph{First-in, first-out (FIFO)} avoids an early switch.
The LLM generates the remaining subgoals of $A$. Once
the robot completes $A$, the LLM plans $B$ from the new state. \emph{Immediate switching (Immediate)} suspends $A$
upon the arrival of $B$ and performs the necessary
transition actions. If the gripper is occupied,
the robot temporarily places the held object on the
nearest feasible surface based on A$^*$ travel time.
The robot then executes $B$ before resuming $A$.

\textbf{LLM-based scheduling.}
We further evaluate the ability of LLMs to jointly
schedule and plan both tasks. 
\emph{Joint planning (Joint)} adopts an open-loop
planning strategy. Upon the arrival of $B$, the LLM
generates a joint sequence of all remaining subgoals
based on the  robot state and action costs.
The robot executes the plan without online revision.
\emph{ReAct-based planning (ReAct)}
evaluates the effectiveness of execution feedback
in task coordination. Inspired by
LLM-Planner~\cite{song2023llmplanner}, the LLM selects one subgoal at a time based on updated  observations and execution feedback.

For a fair comparison, all baselines and RASP have
access to the same task instructions, scene vocabulary,
observations, and execution history at task insertion.

\begin{table*}[!t]
\centering
\caption{Joint success rates and time thresholds at fixed coverage levels}
\label{tab:rasp-main}
\small
\setlength{\tabcolsep}{3pt}
\begin{tabular*}{\textwidth}{@{\extracolsep{\fill}}llrrrrrrr@{}}
\hline
& & & \multicolumn{3}{c}{Response time $d_R(p)$ ($t$) $\downarrow$}
& \multicolumn{3}{c}{Remaining makespan $d_T(p)$ ($t$) $\downarrow$} \\
\cline{4-6}\cline{7-9}
Model & Method & JSR (\%) $\uparrow$
& 25\% & 50\% & 75\% & 25\% & 50\% & 75\% \\
\hline
Qwen3.7-Plus & FIFO & \underline{56.65} & 92.50 & \underline{154.50} & NR & \textbf{92.50} & \underline{154.50} & NR \\
 & Immediate & 46.78 & \underline{86.00} & NR & NR & 140.00 & NR & NR \\
 & Joint & 38.63 & 97.50 & NR & NR & 107.50 & NR & NR \\
 & ReAct & 52.36 & 114.00 & 344.50 & NR & 138.50 & 380.00 & NR \\
 & \textbf{RASP} & \textbf{92.27} & \textbf{76.00} & \textbf{107.00} & \textbf{165.50} & \underline{95.50} & \textbf{133.50} & \textbf{178.50} \\
\hline
DeepSeek-V4.1-Flash & FIFO & \underline{88.41} & 84.00 & 119.00 & 166.00 & \textbf{84.00} & \textbf{119.00} & \textbf{166.00} \\
 & Immediate & 87.55 & \textbf{60.00} & \textbf{86.50} & \textbf{131.00} & 106.00 & 143.00 & 180.50 \\
 & Joint & 69.96 & \underline{68.50} & 102.00 & NR & \underline{92.00} & 140.83 & NR \\
 & ReAct & 73.39 & 71.50 & 115.00 & NR & \underline{92.00} & 143.50 & NR \\
 & \textbf{RASP} & \textbf{94.85} & 72.50 & \underline{101.50} & \underline{147.50} & 95.00 & \underline{131.00} & \underline{170.00} \\
\hline
\end{tabular*}
\par\smallskip
\begin{minipage}{\textwidth}
\footnotesize
Each threshold is the smallest time limit needed to reach the target coverage across all 233 episodes. NR indicates that the method did not reach the target coverage.
For each model and column, boldface marks the best result and underlining marks the second best, including ties.
\end{minipage}
\end{table*}

\begin{figure*}[!t]
\centering
\includegraphics[width=\textwidth]{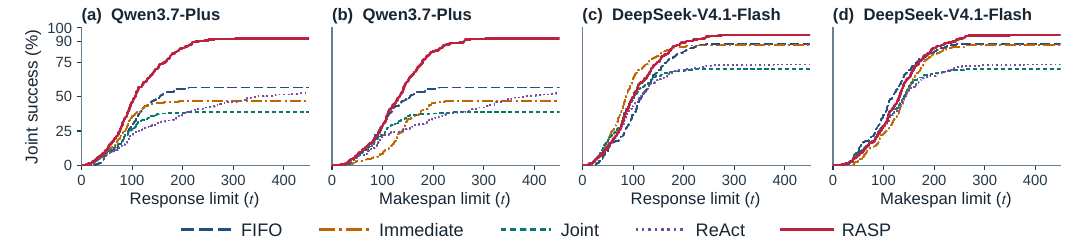}
\caption{Joint success under time limits for Qwen3.7-Plus and DeepSeek-V4.1-Flash.
Time is measured from the arrival of $B$.
In (a) and (c), $B$ must finish within the limit and $A$ may finish later.
In (b) and (d), both tasks must finish within the limit.}
\label{fig:jsr-deadlines}
\end{figure*}

\subsection{Main Results and Analysis}
\label{sec:main-analysis}

\textbf{Joint task success.}
RASP achieves the highest JSR with both models
(Table~\ref{tab:rasp-main}), reaching 92.27\% with
Qwen3.7-Plus and 94.85\% with DeepSeek-V4.1-Flash.
It outperforms FIFO, the strongest baseline.

We manually reviewed the execution logs and identified
several common errors.
Under fixed execution orders, both FIFO and Immediate
struggle to maintain spatial consistency during task
resumption. FIFO sometimes initiates local object search
before completing navigation. Immediate occasionally
attempts to retrieve temporarily placed objects from
their original locations.
Flexible scheduling introduces further challenges in
satisfying manipulation preconditions and temporal
constraints. Joint sometimes omits prerequisite
operations, such as grasping a loaded container before
transport. ReAct incorporates execution feedback and
achieves a higher overall JSR than Joint with both models.
However, this trend reverses in heating and cooling tasks.
ReAct often overlooks elapsed processing time during
intervening operations, leading to processing-time overruns.
RASP addresses these limitations by tracking navigation
progress, object locations, and gripper occupancy.
It checks manipulation preconditions and anticipates
the impact of subsequent operations on ongoing processes.
These mechanisms support reliable task switching and
resumption.

\textbf{Response time and remaining makespan.}
Table~\ref{tab:rasp-main} and
Fig.~\ref{fig:jsr-deadlines} reveal a trade-off between
request responsiveness and overall execution efficiency.
FIFO avoids additional switching and recovery operations
but delays $B$ until $A$ is complete.
Immediate prioritizes $B$ but may incur additional
navigation and manipulation costs during task resumption.
This trade-off is particularly evident with DeepSeek-V4.1-Flash.
Immediate achieves the lowest response time threshold,
whereas FIFO achieves the lowest remaining makespan
threshold at all three coverage levels.
Joint and ReAct allow flexible scheduling, but their
lower JSR limits performance at higher coverage levels.
Neither method reaches 75\% coverage with either model.
RASP balances these objectives by accounting for both
switching and recovery costs during scheduling.
At 75\% coverage with DeepSeek-V4.1-Flash , RASP reduces
the response time threshold by $18.5t$ relative to FIFO
while increasing the remaining makespan threshold
by only $4t$.
With Qwen3.7-Plus, RASP improves both metrics over FIFO
at 50\% coverage, reducing the respective thresholds
by $47.5t$ and $21t$.
As shown in Fig.~\ref{fig:jsr-deadlines}, RASP achieves
the highest joint success rate across all four panels
for time limits of $200t$ and above.
These results demonstrate the advantage of recovery-aware
scheduling in balancing timely service and execution
efficiency while maintaining reliable joint task completion.

\subsection{Ablation Study}
\label{sec:ablation}

To assess the contribution of each component to joint
task success and scheduling efficiency, we evaluate
four variants of RASP. We reuse the same task dependency
graphs and remove one component at a time.
\emph{w/o Advice} removes executable subgoal recommendations.
\emph{w/o Temporal} disables temporal lookahead.
\emph{w/o Spatial} replaces navigation costs with a
constant during schedule evaluation.
\emph{w/o Gripper} removes gripper-state reasoning and
explicit occupancy information from the LLM input.

\begin{table}[t]
\centering
\caption{Ablation results at 50\% and 75\% coverage.
Time thresholds are measured in $t$.}
\label{tab:rasp-ablations}
\footnotesize
\setlength{\tabcolsep}{2pt}
\renewcommand{\arraystretch}{1.08}
\begin{tabular*}{\columnwidth}
{@{\extracolsep{\fill}}lrrrrr@{}}
\hline
& JSR (\%) & \multicolumn{2}{c}{$d_R(p)$ $\downarrow$}
& \multicolumn{2}{c}{$d_T(p)$ $\downarrow$} \\
\cline{3-4}\cline{5-6}
Variant & $\uparrow$ & 50\% & 75\% & 50\% & 75\% \\
\hline
\multicolumn{6}{@{}l}{\textit{Qwen3.7-Plus}} \\
w/o Advice   & 54.08 & 358.50 & NR & 384.50 & NR \\
w/o Temporal & 84.98 & 107.67 & 179.00 & 193.00 & 193.00 \\
w/o Spatial  & \textbf{92.27} & \textbf{91.50}
& \textbf{140.00} & 134.00 & \textbf{175.00} \\
w/o Gripper  & 86.70 & 108.50 & 176.50 & 137.00 & 186.00 \\
\textbf{RASP} & \textbf{92.27} & 107.00 & 165.50
& \textbf{133.50} & 178.50 \\
\hline
\multicolumn{6}{@{}l}{\textit{DeepSeek-V4.1-Flash}} \\
w/o Advice   & 78.54 & 111.00 & 178.50 & 141.50 & 223.50 \\
w/o Temporal & 89.27 & 102.50 & 156.00
& \textbf{131.00} & 178.50 \\
w/o Spatial  & 90.99 & \textbf{93.00}
& \textbf{146.33} & 140.50 & 185.00 \\
w/o Gripper  & 86.70 & 98.50 & 155.50 & 134.00 & 178.50 \\
\textbf{RASP} & \textbf{94.85} & 101.50 & 147.50
& \textbf{131.00} & \textbf{170.00} \\
\hline
\end{tabular*}
\end{table}

\textbf{Joint task success.}
Table~\ref{tab:rasp-ablations} highlights the importance
of executable advice, particularly with Qwen3.7-Plus.
Removing this component reduces JSR by 38.19 percentage
points, indicating the difficulty of translating scheduling
decisions into executable subgoals.
Removing temporal lookahead or gripper-state reasoning
also reduces JSR with both models.
These results support the importance of anticipating
processing deadlines and manipulation constraints
during task coordination.

\textbf{Scheduling efficiency.}
Spatial reasoning primarily influences the trade-off
between response time and remaining makespan.
At 50\% coverage, removing spatial reasoning lowers
the response time threshold but increases the remaining
makespan threshold with both models.
The benefit is more pronounced with DeepSeek-V4.1-Flash.
At 75\% coverage, RASP reduces $d_T$ by $15t$ at an
increase of only $1.17t$ in $d_R$.
The improvement is less consistent with Qwen3.7-Plus, partly due to additional navigation ecovery costs. Across episodes solved by both variants, spatial
reasoning reduces the average travel distance by
approximately 5.6\% with both models.
In one episode, the robot must deliver a cup to the
living room and turn on a coffee machine in the kitchen.
Without spatial reasoning, it visits the kitchen first
and returns to the bathroom for the cup.
With both models, RASP delivers the cup first and
avoids this return trip.
It reduces the travel distance from 21.75\,m to
9.50\,m and the remaining makespan from $112t$ to
$51t$, at a $12t$ increase in response time.

\label{deployment}
\subsection{Real-Robot Deployment}
\label{sec:exp-physical}

We deploy RASP on a wheeled dual-arm robot in a three-room
household testbed. The robot uses A$^*$ on a semantic SLAM
map for navigation. For manipulation, we fine-tune
$\pi_{0.5}$~\cite{pmlr-v305-black25a} on demonstrations
from the testbed. A multimodal model estimates gripper
occupancy from images. The robot holds at most one object
across both grippers.

\section{Conclusion}

We proposed RASP for task insertion in household mobile
manipulation. RASP combines partial-order task planning
with spatial, temporal, and gripper-state reasoning to
coordinate task switching and resumption.
Across 233 evaluation episodes, RASP achieved the highest
joint success rate with both LLMs while balancing response
time and remaining makespan.
We further demonstrated its feasibility on a wheeled
dual-arm robot in a three-room household testbed.
Our current formulation assumes reliable execution of
feasible subgoals. Future work will address execution
uncertainty and adaptive recovery from navigation and
manipulation failures.

\bibliographystyle{IEEEtran}
\bibliography{custom}
\newpage

\vfill

\end{document}